%% file: main.tex
\documentclass[sigconf,nonacm]{acmart}
\usepackage{graphicx}
\title{When Does Reranking Resolve Conflicts\texorpdfstring{\\}{ }in Conversational Memory?}
\author{Jinhu Qi}
\authornote{Jinhu Qi and Wentao Zhang contributed equally to this work.}
\affiliation{%
  \institution{The Chinese University of Hong Kong}
  \city{Hong Kong}
  \country{China}}
\email{jhqi25@cse.cuhk.edu.hk}

\author{Wentao Zhang}
\authornotemark[\value{footnote}]
\affiliation{%
  \institution{Macao Polytechnic University}
  \city{Macao}
  \country{China}}
\email{p2522808@mpu.edu.mo}

\author{Bingguang Hao}
\affiliation{%
  \institution{University of Electronic Science and Technology of China}
  \city{Chengdu}
  \country{China}}
\email{bingguanghao7@gmail.com}

\author{Irwin King}
\affiliation{%
  \institution{The Chinese University of Hong Kong}
  \city{Hong Kong}
  \country{China}}
\email{king@cse.cuhk.edu.hk}


\begin{document}
\input{sections/abstract}
\maketitle
\pagestyle{plain}
\input{sections/workshop-body}

\bibliographystyle{ACM-Reference-Format}
\bibliography{references-workshop}
\end{document}

%% file: sections/abstract.tex
\begin{abstract}
Conversational memory systems frequently retrieve conflicting reports of past states, yet standard benchmark replays conflate delivering relevant evidence with selecting the report that matches a question's temporal direction. On LongMemEval-S (470 questions), MemReranker-4B raises accepted answers from 287 to 323 over hybrid fusion under a fixed reader and token budget; on 180 native MemConflict questions over full observed histories, it raises blind acceptance from 51 to 72. To isolate direction-sensitive selection, we construct four-way date-swap tests that exchange report dates while holding candidate pools, wording, and questions fixed across earlier/later directions. All nine page scorers pass 0/32 LongMemEval-S report-order histories, and even an oracle constant-offset correction recovers at most 2/32 for Qwen3-8B. On 100 MemConflict report pairs queried the next day, MemReranker-4B and BGE-Reranker-v2-M3 pass 0/100, unconditionally favoring the later report on 90 and 70 pairs; shifting the query 91 days later drops MemReranker's always-later count to 25 while passes stay at 0/100, and Qwen3-8B passes drop from 1--30 to 0--4 across equivalent wordings. Conversely, delivering both reports resolves many ranker errors: unlabeled lexical pairing lifts 14B four-way passes on LongMemEval-S from 2/32 to 10--11/32, and supplying the correct report label lifts Gemma 3 12B eight-way naming on MemConflict from 43/100 to 99/100. Evaluating conversational memory thus requires separating evidence delivery, direction-sensitive selection, and answer generation. (The first author of this paper is a student.)
\end{abstract}

%% file: sections/workshop-body.tex
\section{Introduction}
\label{sec:intro}

Conversational memory agents retrieve and rerank past dialogue records before an LLM reader answers a user query \citep{tan2025rmm,li2026memreranker,roxy2026original}. When a history contains conflicting statements---such as updated preferences, evolving schedules, or differing reports across sessions---finding the relevant conversation does not guarantee the right answer. In one documented case, a user states on Tuesday, August 22 that he had played cards the previous Friday, yet the system answers August 22 \citep{roxy2026original}: the utterance was retrieved, but end-to-end accuracy alone leaves open whether the scorer resolved the temporal relation or merely delivered a plausible timestamp.

\begin{figure*}[t]
\centering
\includegraphics[width=0.92\textwidth]{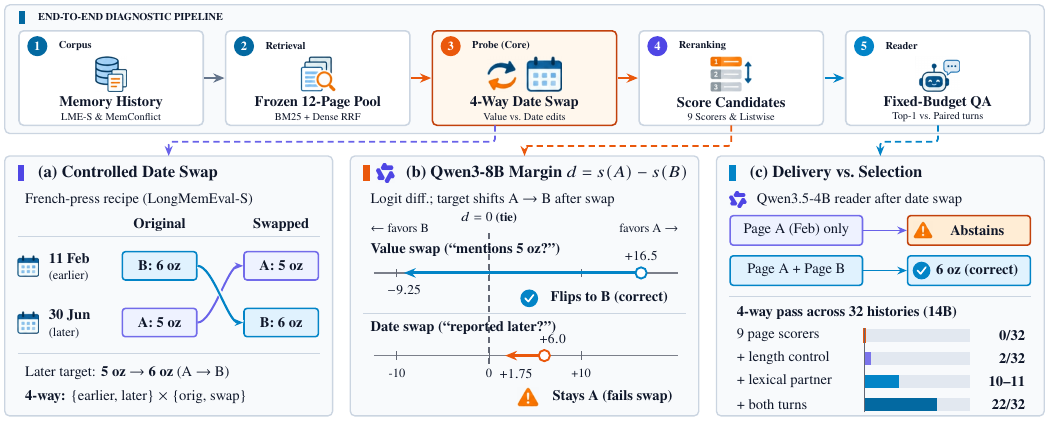}
\caption{End-to-end diagnostic pipeline on the LongMemEval-S French-press history. Top: five-stage workflow from corpus retrieval to fixed-budget QA. \textbf{(a)} Four-way date swap flips the later target from 5\,oz to 6\,oz. \textbf{(b)} Qwen3-8B flips on values ($+16.5 \rightarrow -9.25$) but stays on A after swapping dates ($+6.0 \rightarrow +1.75$). \textbf{(c)} Delivering top-1 A alone yields abstention, whereas pairing A and B recovers 6\,oz and lifts 14B four-way passes from 2/32 to 10--11/32 (lexical) and 22/32 (both turns).}
\Description{Two-tier diagnostic flowchart: top tier shows five pipeline stages with icons; bottom tier shows controlled date swap, Qwen3-8B score margins, and fixed-reader recovery across 32 histories.}
\label{fig:recipe}
\end{figure*}

Consider two reports of a French-press recipe from the same LongMemEval-S history (Figure~\ref{fig:recipe}): the user first reports six ounces of water per tablespoon of coffee (11 February) and later reports five ounces (30 June). A scorer that locates the five-ounce record already reads the value, yet answering which ratio was reported \emph{later} requires binding each value to its report date and obeying the requested temporal direction. Swapping the two values while keeping dates fixed causes Qwen3-8B to flip its preference from page A to page B ($+16.5 \rightarrow -9.25$). Swapping the two dates while keeping values fixed narrows its margin from $+6.0$ to $+1.75$ and still selects A. Even when ranking fails, delivering both reports allows a fixed reader to recover six ounces rather than abstaining on A alone.

Aggregate QA gains under a fixed reader and token budget conflate two distinct mechanisms: \emph{evidence delivery} (admitting missing facts into the reader's budget) and \emph{direction-sensitive selection} (choosing the applicable record over a conflicting alternative). A ranker can raise benchmark QA simply by favoring newer passages on update-heavy queries without tracking temporal direction. We disentangle these mechanisms across LongMemEval-S \citep{wu2025longmemeval} and MemConflict \citep{tao2026memconflict} with three contributions:
\begin{itemize}
\item \textbf{Controlled four-way report-order evaluation.} We exchange report dates while holding candidate pools, wording, and questions fixed, crossing both date worlds with \emph{earlier} and \emph{later} queries. Passing all four decisions rules out both a constant page preference and an unconditional recency bias.
\item \textbf{Empirical separation of QA gains and temporal selection.} Relative to hybrid fusion, MemReranker-4B adds 36 accepted answers on 470 LongMemEval-S questions and 21 on 180 native MemConflict questions. Yet MemReranker and BGE each pass 0/100 MemConflict report-order pairs (favoring the later report on 90 and 70 pairs), and shifting query dates or wording exposes sharp prompt and recency dependence.
\item \textbf{Matched tests of evidence delivery and reader output.} Unlabeled lexical turn pairing lifts 14B four-way history passes on LongMemEval-S from 2/32 to 10--11/32 over a length control. On MemConflict, supplying the correct A/B report label lifts Gemma 3 12B eight-way naming consistency from 43/100 to 99/100, showing that unguided errors stem from report selection rather than extraction.
\end{itemize}

\section{Experimental Setup and Protocol}
\label{sec:setup}

\paragraph{Corpora, frozen pools, and models}
Following LongMemEval \citep{wu2025longmemeval}, we fix the page index and study reranking and packing downstream of retrieval. On LongMemEval-S (470 answerable questions; 30 abstentions scored separately), we fuse BM25 and Qwen3-Embedding (0.6B) chunk rankings via reciprocal rank fusion (RRF) \citep{robertson2009bm25,cormack2009rrf,zhang2025qwenembedding} and freeze the top 12 distinct session-local pages, so evidence changes arise only from reordering or packing. Our evaluation spans five suites: (i) 470-question LongMemEval-S replay and a 120-question source audit; (ii) 120 synthetic short-page controls; (iii) 120 deduplicated edited histories (38 shared IDs with the audit, verified by exclusion) plus 35 histories for listwise joint scoring; (iv) 100 MemConflict report pairs; and (v) 180 native MemConflict full-history questions.

We evaluate general Qwen3 checkpoints (4B, 8B) via next-token \texttt{yes}/\texttt{no} logit differences \citep{qwen2025qwen3}, dedicated Qwen3-Reranker-4B \citep{zhang2025qwenembedding}, MemReranker-4B (under shared and default prompts) \citep{li2026memreranker}, BGE-Reranker-v2-M3 \citep{baai2024bgereranker}, Olmo~3~7B Instruct, and dense reasoning models ReasonIR-8B and ReasonEmbed-4B \citep{shao2025reasonir,reasonembed2026}. Fixed readers (Qwen3.5-4B or Qwen3-14B) decode greedily up to 512 tokens under a 2,048-token evidence cap. Corpus-wide replay uses the benchmark rubric; audited subsets and MemConflict use blind model judges (Qwen3-14B, Gemma~3~12B, Olmo~3~7B) with system identity hidden.

\paragraph{Counterfactual validity and four-way reversal}
Let $q$ be a dated question, $p_A$ and $p_B$ two candidate records, and $b$ the deciding relation. A \emph{valid} record supplies a fact applicable to the entity, time, or state requested by $q$; an \emph{invalid alternative} supports a plausible answer under a different constraint; an \emph{ordinary topical negative} offers no competing answer. In each paired intervention, $p_A$ is valid in world~0 and $p_B$ is valid in world~1 while keeping $q$ and candidate identities fixed. Writing the within-scorer margin $d_w = s_w(p_A) - s_w(p_B)$, we require a \emph{strict reversal}:
\begin{equation}
\text{strict reversal} = \mathbf{1}[d_0 > 0 > d_1],
\label{eq:strict}
\end{equation}
where ties fail. For temporal probes (report order and date windows), we cross both worlds with opposite question directions (\emph{earlier} vs.\ \emph{later}, or \emph{before} vs.\ \emph{on-or-after}). A history passes the \emph{four-way test} only when the valid record strictly beats its alternative across all four world $\times$ direction combinations, ruling out both a constant page preference and an unconditional bias toward newer timestamps.

\section{Evidence Delivery in Natural Histories}
\label{sec:natural}

\paragraph{Candidate depth creates budget competition}
Widening the Qwen3-4B candidate pool on LongMemEval-S from 12 pages to 24, 40, 80, and full history raises marked-turn availability from 91.70\% to 100.00\%, yet \emph{lowers} delivered coverage inside the 2,048-token cap from 66.66\% to 65.29\%, 64.29\%, 62.73\%, and 61.35\% while increasing median RTX~4090 latency (60-question sample) from 1.64\,s to 20.45\,s. For 431 questions already complete in top-12, expanding to 80 candidates lowers delivered coverage (70.41\% $\rightarrow$ 65.67\%) via budget competition; only 39 incomplete pools gain (25.17\% $\rightarrow$ 30.21\%).

\paragraph{Fixed-budget benchmark replay}
Table~\ref{tab:corpus-matched} compares reranking policies on all 470 LongMemEval-S questions using a fixed Qwen3-14B reader, 12-page pool, and 2,048-token budget, reusing one canonical answer per identical reader input. MemReranker-4B corrects 69 fusion answers and loses 33 ($+7.7$ percentage points, 95\% question-bootstrap CI $[3.4, 11.9]$; $+7.7$ pp $[3.3, 12.0]$ on the 418 pools without post-question pages). Packing granularity interacts strongly with ranking: with Qwen3.5-4B under the same 2,048-token cap, switching from whole-page to chunk admission lifts marked-turn completeness from 226 to 281 for fusion (QA $315 \rightarrow 327$, the highest 4B score) and from 258 to 301 for Qwen3-8B (QA $314 \rightarrow 315$).

\begin{table}[t]
\centering\small
\caption{LongMemEval-S replay (fixed Qwen3-14B reader, 12-page pool, 2,048-token cap). Marks: all annotated chunks delivered; Time/Update: temporal-reasoning and knowledge-update subsets.}
\label{tab:corpus-matched}
\setlength{\tabcolsep}{2.5pt}
\begin{tabular*}{\columnwidth}{@{\extracolsep{\fill}}lrrrr@{}}
\toprule
Evidence policy & Marks/470 & QA/470 & Time/127 & Update/72 \\
\midrule
Fusion & 226 & 287 & 67 & 46 \\
Qwen3-8B & 258 & 305 & 70 & 61 \\
Qwen3-Reranker-4B & 240 & 286 & 64 & 59 \\
MemReranker-4B & 309 & 323 & 78 & 62 \\
Top-four recency & 140 & 266 & 55 & 56 \\
BM25 turn pair & 125 & 279 & 75 & 50 \\
\bottomrule
\end{tabular*}
\end{table}

\paragraph{Recency mimics conflict resolution---and natural labels are noisy}
Auditing 120 hash-sampled LongMemEval-S questions yields 92 sufficient pools and 37 nominated conflict pairs (36 questions). Fusion exhibits 10 conflict inversions (ranking the invalid alternative above the valid record); Qwen3-8B corrects seven and introduces four ($-5.6$ pp, 95\% CI $[-22.2, 11.1]$), while MemReranker-4B has 5--6 inversions. Crucially, all seven Qwen3-8B corrections favor a newer update, and merely sorting the top four fusion pages by recency reproduces all seven---yet loses 21 accepted answers overall (266 vs.\ 287, Table~\ref{tab:corpus-matched}) and misses all 5/5 audited pairs where an older fact outweighs a newer unexecuted plan (e.g., sneakers currently under the bed vs.\ a later plan to buy a shoe rack, where both recency and Qwen3-8B prefer the plan). Moreover, independent model judges show low agreement on natural conflict orientation ($\kappa=0.082$), and only 4/37 pairs retain their nominated direction under passage-order reversal. We therefore turn to constructed date swaps where validity is established by design.

\section{Counterfactual Selection and Cue Visibility}
\label{sec:counterfactual}

\paragraph{Short controls rule out surface shortcuts}
On 120 template pairs, crossing entity bindings with clause order (32 pairs) breaks a position heuristic (32 aligned, 0 opposed), while Qwen3-8B passes 30/32 and Qwen3-4B passes 31/32 across layouts (fusion 3/32). Equal-length filler-free updates (40 pairs) yield 39/40 for both 8B and 4B (22/40 for Qwen3-Reranker-4B). Adding 703 unrelated words to all four pages (1,011--1,039 tokens) drops 4B from 88 to 68/120 ($-16.7$ pp $[-26.7, -7.5]$), while 8B holds at 99--100/120 (vs.\ 109 short), ruling out input length as the primary cause.

\paragraph{Original histories expose directional failures}
Table~\ref{tab:source-baselines} evaluates nine scoring settings across 120 deduplicated edited LongMemEval-S histories: 51 two-world document edits (entity, attribute, or state), 34 date windows, 32 report-order histories, and 7 body-state contrasts. On entity and attribute edits, MemReranker-4B passes 21/51, while both Qwen3-8B and the dedicated Qwen3 reranker pass 19/51 (vs.\ 3/51 for fusion), including 6--9/19 on lexical-invariant subsets preserving page length and BM25 term counts. Yet on four-way \emph{report order}, \textbf{all nine settings pass 0/32 histories}, and date windows reach at most 2/34 (Qwen3-8B). Across five report-order histories with matched value controls on identical records, Qwen3-Reranker-4B passes 3/5 value swaps but 0/5 date swaps; in the French-press case (Figure~\ref{fig:recipe}), Qwen3-8B flips from $+16.5$ to $-9.25$ on values yet stays positive ($+6.0 \rightarrow +1.75$) on dates.

\begin{table}[t]
\centering\small
\setlength{\tabcolsep}{2.3pt}
\caption{Counterfactual passes on 120 edited LongMemEval-S histories. Document pairs require both worlds; temporal and state columns require all four world $\times$ direction decisions.}
\label{tab:source-baselines}
\begin{tabular*}{\columnwidth}{@{\extracolsep{\fill}}lrrrrr@{}}
\toprule
Scorer & Doc & Top-1 & Win. & Order & State \\
 & (51) & (51) & (34) & (32) & (7) \\
\midrule
Fusion & 3 & 1 & 0 & 0 & 0 \\
Qwen3-4B & 17 & 15 & 1 & 0 & 0 \\
Qwen3-8B & 19 & 15 & 2 & 0 & 1 \\
Qwen3-Reranker-4B & 19 & 14 & 1 & 0 & 0 \\
Olmo 3 7B Instruct & 1 & 0 & 0 & 0 & 0 \\
ReasonEmbed-4B & 1 & 1 & 0 & 0 & 0 \\
ReasonIR-8B & 5 & 2 & 0 & 0 & 0 \\
MemReranker-4B (shared) & 21 & 18 & 0 & 0 & 2 \\
MemReranker-4B (default) & 21 & 19 & 0 & 0 & 1 \\
\bottomrule
\end{tabular*}
\end{table}

\begin{figure*}[t]
\centering
\includegraphics[width=0.92\textwidth]{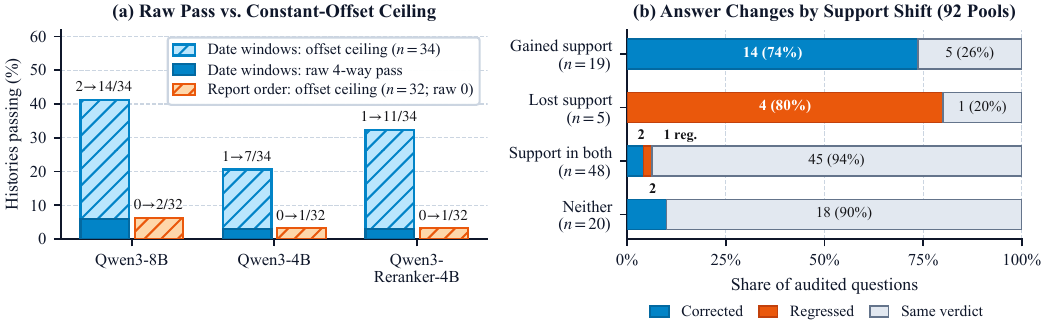}
\caption{Diagnostic separation of selection and delivery on LongMemEval-S. \textbf{(a)} Four-way raw passes vs.\ oracle constant-offset ceiling ($L < t < U$): report-order recoverability stays $\le 2/32$ across scorers. \textbf{(b)} Verdict transitions from fusion to Qwen3-8B replay across 92 audited pools: 14/19 gaining support improve, while 4/5 losing support regress.}
\Description{Two-panel figure: (a) grouped bar chart comparing raw pass and constant-offset ceiling for date windows and report order across three Qwen3 scorers; (b) horizontal stacked bar chart of answer corrections and regressions stratified by support gain or loss across 92 audited pools.}
\label{fig:analysis}
\end{figure*}

\paragraph{A constant page preference cannot explain the errors}
For Qwen3-8B, 28 of 32 report-order histories favor the same page across all four decisions. To test whether a static baseline page advantage explains this, we align all four margins to $d = s(p_A) - s(p_B)$, letting $L$ be the largest $d$ where $B$ is valid and $U$ the smallest $d$ where $A$ is valid. Subtracting a history-specific constant offset $t$ recovers all four decisions if and only if
\begin{equation}
L < t < U.
\label{eq:offset}
\end{equation}
Choosing $t$ with oracle access to all four labels gives an optimistic ceiling. As shown in Figure~\ref{fig:analysis}(a), Qwen3-8B admits such an offset on 14/34 date windows (2 raw) but only \textbf{2/32 report orders} (0 raw); Qwen3-4B admits 7/34 and 1/32, and Qwen3-Reranker-4B admits 11/34 and 1/32. Excluding the 38 IDs shared with the natural audit preserves the exact pattern (9/25 date windows vs.\ 1/21 report orders for 8B). Thus the margins themselves are ordered inconsistently with temporal direction.

\paragraph{Cue visibility and joint listwise scoring}
Moving the deciding binding from local pages into a shared prefix restores Qwen3-8B reversals on short templates from 0/40 (hidden/neutral) to 30/40 (vs.\ 32/40 local), yet fails on eight pilot original histories (3/8 local $\rightarrow$ 0/8 shared; 4B goes 3/8 $\rightarrow$ 2/8). We next test listwise joint scoring \citep{sun2023rankgpt,roxy2026original} on 35 original histories (8 pilot + 9 each from entity, window, and report-order strata), presenting both candidate pages and decisive shared turns in both candidate orders with matched prompt lengths. Requiring strict reversal in \emph{both} presentation orders yields \textbf{0/35 for Qwen3-4B} (a parsing-free forced-choice logit readout on the same 4B weights also yields 0/35) and \textbf{1/35 for Qwen3-8B} (unchanged even if all 14 unparsed calls are granted). Jointly viewing both pages does not produce order-stable conflict resolution.

\section{Evidence Delivery, Reader Answers, and External Validation}
\label{sec:transfer}

\subsection{LongMemEval-S: Delivering a Second Report}

\paragraph{Readers resolve pairs that rankers misorder}
When Qwen3-8B ranks the wrong page first on 40 report-order trials (20 histories), passing both target pages to Qwen3.5-4B yields 31/40 order-stable accepted answers; passing only the two located turns raises this to 35/40, and appending parsed dates yields 37/40 (39 misordered date-window trials: 25, 23, and 28). Across all 32 report-order histories (128 trials), appending the competing report's turn to the top-ranked turn lifts 4B acceptance from 43/128 to 120/128 ($+60.2$ pp, 95\% history-bootstrap CI $[53.1, 67.2]$).

\paragraph{Unlabeled lexical pairing}
To deliver a partner without source labels, we rank pre-question user turns in the 12-page pool by BM25, keep the first turn, and append the top turn from a \emph{different} page (vs.\ a closest-length turn from a third page; median gap 2 tokens). Evaluated with Qwen3-14B and two independent blind graders (Gemma 3 12B and Olmo 3 7B, $\kappa=0.810$), lexical pairing recovers both target turns on 48/128 trials (vs.\ 6/128 control), raising accepted answers from 50 to 70 (both graders) and strict four-way history passes from \textbf{2/32 to 10--11/32} (Gemma paired gain $+28.1$ pp $[12.5, 46.9]$; both oracle turns achieve 22/32, Figure~\ref{fig:recipe}c). Under Gemma grading, lexical pairing answers 44/48 when both turns arrive, 26/52 with one, and 0/28 with neither.

\paragraph{Matched slots and support-driven replay gains}
Substituting a length-matched valid excerpt into the same evidence slot on 19 audited questions yields 17/19 complete answers (18/19 for 14B under blind Olmo grading), vs.\ 0/19 for a conflicting or topical-neutral excerpt. Across the 92 audited sufficient pools, Qwen3-8B whole-page reranking raises complete support from 53 to 67 and complete answers from 45 to 58 ($+14.1$ pp $[4.3, 23.9]$; blind regrade $48 \rightarrow 57$, $+9.8$ pp $[0.0, 19.6]$; 14B blind regrade $48 \rightarrow 59$). Figure~\ref{fig:analysis}(b) shows that 14/18 improvements coincide with gained support and 4/5 regressions with lost support. Across all 470 questions, however, the net rubric change is $-3$ for 4B ($314 \rightarrow 311$) and $+18$ for 14B ($287 \rightarrow 305$), both with confidence intervals crossing zero.

\subsection{External Validation on MemConflict}
\label{sec:memconflict}

We replicate our controlled and native evaluations on 30 synthetic MemConflict personas \citep{tao2026memconflict}: 100 constructed residence/employer report pairs and 180 native questions retrieved over full dialogue prefixes (median 202.5 pages, range 40--327).

\begin{table}[t]
\centering\small
\setlength{\tabcolsep}{1.8pt}
\caption{MemConflict external tests (100 report pairs). \textbf{A}: Wording and query-date shift (1 vs.\ 91 days after later report); E/L strict wins (/200), Four 4-way passes (/100). \textbf{B}: Two-turn retrieval (Qwen3-14B). \textbf{C}: Gemma~3~12B given both dated turns in both orders (800 trials).}
\label{tab:external}
\begin{tabular*}{\columnwidth}{@{\extracolsep{\fill}}llrrrrrr@{}}
\toprule
\multicolumn{8}{@{}l}{\textbf{A. Independent page scores across wording and query date}} \\
 & & \multicolumn{3}{c}{MemReranker-4B} & \multicolumn{3}{c}{Qwen3-8B} \\
\cmidrule(lr){3-5}\cmidrule(l){6-8}
Wording & Days & E & L & Four & E & L & Four \\
\midrule
Earlier/later & 1/91 & 10/71 & 190/127 & 0/0 & 139/109 & 125/121 & 16/4 \\
First/second & 1/91 & 10/72 & 192/134 & 0/1 & 140/84 & 84/118 & 1/0 \\
Older/recent & 1/91 & 13/70 & 191/134 & 0/0 & 149/104 & 149/128 & 30/3 \\
\bottomrule
\end{tabular*}

\vspace{2.5pt}
\begin{tabular*}{\columnwidth}{@{\extracolsep{\fill}}llrrr@{}}
\toprule
\multicolumn{5}{@{}l}{\textbf{B. Two retrieved turns, Qwen3-14B reader (400 trials / 100 pairs)}} \\
Page pool & Selector & Both/400 & Correct/400 & Four/100 \\
\midrule
Controlled & BM25 / BGE & 0 / 62 & 38 / 151 & 0 / 14 \\
BM25 top 12 & BM25 / BGE & 0 / 32 & 39 / 101 & 0 / 7 \\
BM25 top 12 & Endpoint rule & 148 & 229 & 38 \\
\bottomrule
\end{tabular*}

\vspace{2.5pt}
\begin{tabular*}{\columnwidth}{@{\extracolsep{\fill}}lrrr@{}}
\toprule
\multicolumn{4}{@{}l}{\textbf{C. Gemma 3 12B with both target turns supplied}} \\
Requested output & Correct/800 & Both ord./400 & All 8/100 \\
\midrule
Report label (A/B) & 734 & 343 & 57 \\
City or company name & 709 & 314 & 43 \\
Name, given correct label & 799 & 399 & 99 \\
\bottomrule
\end{tabular*}
\end{table}

\paragraph{Wording and query-date sensitivity (Table~\ref{tab:external}A)}
Queried one day after the later report with original \emph{earlier/later} wording, MemReranker and BGE-Reranker-v2-M3 both pass 0/100 pairs (BGE: 30/200 earlier, 171/200 later), choosing the later report on all four decisions for 90 and 70 pairs. Shifting only the query date to 91 days later drops MemReranker's always-later pairs from 90 to 25 (earlier $10 \rightarrow 71$, later $190 \rightarrow 127$), yet four-way passes stay at 0/100 (0--1/100 across all wordings). Qwen3-8B passes 16, 1, and 30 pairs at one day under \emph{earlier/later}, \emph{first/second}, and \emph{older/more recent}, dropping sharply to 4, 0, and 3 at 91 days. Direction sensitivity thus depends heavily on surface phrasing and recency relative to the query date.

\paragraph{Turn retrieval and reader label-vs.-value gap (Table~\ref{tab:external}B--C)}
Selecting two cross-page turns for Qwen3-14B, BGE outperforms BM25 by $+28.3$ pp ($[20.6, 36.0]$) with target pages guaranteed and $+15.5$ pp ($[9.8, 21.3]$) within BM25 top-12 episode pools (with both turns visible, Qwen3-14B answers 32/32; requested turn only, 65/68; alternative only, 2/68). A question-blind endpoint heuristic taking first and last session turns scores 229/400 in episode-bounded windows because target sessions form the endpoints, but collapses to 2/100 recovery over full pre-question histories (BM25 top-12 recovers 20/100). Given both dated target turns with A/B labels across all eight world $\times$ direction $\times$ order presentations, Gemma 3 12B passes 57/100 pairs when returning the report label (A/B) vs.\ 43/100 when returning the city or company name ($+14.0$ pp $[5.0, 22.8]$). All 91 naming errors output the competing report's value; inserting the correct A/B label before the unchanged prompt eliminates all 91 errors (799/800; \textbf{99/100 eight-way passes}, lifting employer pairs from 1/44 to 44/44).

\paragraph{Native full-history MemConflict replay (Table~\ref{tab:native-history})}
On 180 native MemConflict questions (60 per conflict type) retrieved over all dialogue through the question session (12-page RRF pool, 2,048-token cap, Qwen3-14B), MemReranker raises reference-session delivery from 62 to 104 and blind Olmo acceptance from 51 to 72 ($+11.7$ pp, persona-bootstrap CI $[5.6, 18.3]$; question-directed Gemma grading $51 \rightarrow 87$, $+20.0$ pp $[12.8, 27.2]$; excluding 24 dynamic yes/no questions gives 55 vs.\ 37 of 156). Newest-page sorting (23/180) and endpoint turns (21/180) fail severely. Strong native QA gains thus coexist directly with 0/100 four-way temporal selection.

\begin{table}[t]
\centering\small
\caption{Native MemConflict replay (180 questions over full dialogue prefixes; fixed Qwen3-14B reader). Sess.: all reference-event sessions touched; Cond./Dyn./Static: Olmo grades (/60).}
\label{tab:native-history}
\setlength{\tabcolsep}{2.2pt}
\begin{tabular*}{\columnwidth}{@{\extracolsep{\fill}}lrrrrrr@{}}
\toprule
Policy & Sess. & Cond. & Dyn. & Static & Olmo & Gemma \\
\midrule
Fusion & 62 & 29 & 17 & 5 & 51 & 51 \\
BM25 & 68 & 38 & 11 & 8 & 57 & 70 \\
MemReranker-4B & 104 & 37 & 24 & 11 & 72 & 87 \\
Newest pages & 59 & 4 & 17 & 2 & 23 & 26 \\
Endpoint turns & 68 & 2 & 16 & 3 & 21 & 26 \\
\bottomrule
\end{tabular*}
\end{table}

\balance
\section{Related Work, Limitations, and Conclusion}
\label{sec:conclusion}

\paragraph{Related work}
Multi-session benchmarks such as LoCoMo, LongMemEval, and MemConflict evaluate long-horizon retrieval \citep{maharana2024locomo,wu2025longmemeval,tao2026memconflict}, while reflective memory managers and listwise rerankers surface relevant records \citep{tan2025rmm,sun2023rankgpt,roxy2026original}. NevIR evaluates retrieval under negation \citep{nev2024}, TempRAGEval tests time-sensitive retrieval \citep{mrag2025}, and MemReranker targets memory retrieval under temporal and dialogue constraints \citep{li2026memreranker}; our four-way swaps instead fix queries and pools while intervening on report dates. Set-selection and utilization studies (SetR, UtilMem, CounterMem) examine context utility \citep{lee2025setr,qing2026utilmem,baklanov2026countermem}, which we link directly to direction-sensitive ranking failures.

\paragraph{Limitations}
Natural conflict labels show low cross-model agreement, and source-sufficiency labels originate from one development pass (checked by blind multi-model regrading). Edited histories and the 35-history listwise suite are curated probes rather than uniform samples, though excluding all 38 shared IDs preserves our conclusions. Our findings target frozen open-weight models under budgeted prompting; training direction-aware rerankers remains future work.

\paragraph{Conclusion}
Reranking substantially raises end-to-end QA when it delivers missing evidence into a tight budget, adding 36/470 answers on LongMemEval-S and 21/180 on native MemConflict. Yet four-way date swaps expose that the same rerankers rely on recency and prompt phrasing rather than temporal order (0/32 on LongMemEval-S; 0/100 for MemReranker and BGE on MemConflict), and listwise scoring fails across orders ($\le 1/35$). Delivering both competing reports---and separating report selection from extraction---recovers most errors. Benchmarks should therefore measure evidence delivery, direction-sensitive selection, and reader attribution separately.

%% file: main.bbl

\begin{thebibliography}{19}


\ifx \showCODEN    \undefined \def \showCODEN     #1{\unskip}     \fi
\ifx \showISBNx    \undefined \def \showISBNx     #1{\unskip}     \fi
\ifx \showISBNxiii \undefined \def \showISBNxiii  #1{\unskip}     \fi
\ifx \showISSN     \undefined \def \showISSN      #1{\unskip}     \fi
\ifx \showLCCN     \undefined \def \showLCCN      #1{\unskip}     \fi
\ifx \shownote     \undefined \def \shownote      #1{#1}          \fi
\ifx \showarticletitle \undefined \def \showarticletitle #1{#1}   \fi
\ifx \showURL      \undefined \def \showURL       {\relax}        \fi
\providecommand\bibfield[2]{#2}
\providecommand\bibinfo[2]{#2}
\providecommand\natexlab[1]{#1}
\providecommand\showeprint[2][]{arXiv:#2}
\makeatletter
\@ifundefined{NAT@parse@date}{}{\let\NAT@parse@date@orig\NAT@parse@date}
\@ifundefined{NAT@parse@date}{}{\def\NAT@parse@date#1#2#3#4#5#6@@{\NAT@parse@date@orig#1#2#3#4#5#6@@\def\NAT@tempyear{0000}\def\NAT@tempexlab{{?}}\ifx\NAT@year\NAT@tempyear\ifx\NAT@exlab\NAT@tempexlab\def\NAT@date{[n.\,d.]}\else\edef\NAT@date{[n.\,d.]\NAT@exlab}\fi\fi}}
\makeatother

\bibitem[Anonymous(2026)]%
        {roxy2026original}
\bibfield{author}{\bibinfo{person}{Anonymous}.} \bibinfo{year}{2026}\natexlab{}.
\newblock \bibinfo{title}{{ROXY}: Generative Indexing and Conflict-Aware Reranking for Long-Horizon Conversational Memory}.
\newblock \bibinfo{howpublished}{OpenReview preprint}.
\newblock
\urldef\tempurl%
\url{https://openreview.net/pdf?id=edxkMD5v3I}
\showURL{%
\tempurl}


\bibitem[Baklanov et~al\mbox{.}(2026)]%
        {baklanov2026countermem}
\bibfield{author}{\bibinfo{person}{Mikhail Baklanov}, \bibinfo{person}{Oren Barkan}, {and} \bibinfo{person}{Noam Koenigstein}.} \bibinfo{year}{2026}\natexlab{}.
\newblock \showarticletitle{{CounterMem}: Counterfactual Evaluation of Non-Parametric Memory Use in Retrieval-Augmented Generation}. In \bibinfo{booktitle}{\emph{Findings of EMNLP}}. \bibinfo{pages}{22332--22348}.
\newblock
\href{https://doi.org/10.18653/2026.findings-emnlp.1054}{doi:\nolinkurl{10.18653/2026.findings-emnlp.1054}}


\bibitem[{Beijing Academy of Artificial Intelligence}(2024)]%
        {baai2024bgereranker}
\bibfield{author}{\bibinfo{person}{{Beijing Academy of Artificial Intelligence}}.} \bibinfo{year}{2024}\natexlab{}.
\newblock \bibinfo{title}{{BGE-Reranker-v2-M3}}.
\newblock \bibinfo{howpublished}{Hugging Face Model Hub}.
\newblock
\urldef\tempurl%
\url{https://huggingface.co/BAAI/bge-reranker-v2-m3}
\showURL{%
\tempurl}


\bibitem[Chen et~al\mbox{.}(2026)]%
        {reasonembed2026}
\bibfield{author}{\bibinfo{person}{Jianlyu Chen}, \bibinfo{person}{Junwei Lan}, \bibinfo{person}{Chaofan Li}, \bibinfo{person}{Defu Lian}, {and} \bibinfo{person}{Zheng Liu}.} \bibinfo{year}{2026}\natexlab{}.
\newblock \showarticletitle{{ReasonEmbed}: Enhanced Text Embeddings for Reasoning-Intensive Document Retrieval}. In \bibinfo{booktitle}{\emph{Proceedings of ACL}}. \bibinfo{pages}{1203--1221}.
\newblock
\href{https://doi.org/10.18653/v1/2026.acl-long.54}{doi:\nolinkurl{10.18653/v1/2026.acl-long.54}}


\bibitem[Cormack et~al\mbox{.}(2009)]%
        {cormack2009rrf}
\bibfield{author}{\bibinfo{person}{Gordon~V. Cormack}, \bibinfo{person}{Charles L.~A. Clarke}, {and} \bibinfo{person}{Stefan Buettcher}.} \bibinfo{year}{2009}\natexlab{}.
\newblock \showarticletitle{Reciprocal Rank Fusion Outperforms Condorcet and Individual Rank Learning Methods}. In \bibinfo{booktitle}{\emph{Proceedings of ACM SIGIR}}. \bibinfo{pages}{758--759}.
\newblock
\href{https://doi.org/10.1145/1571941.1572114}{doi:\nolinkurl{10.1145/1571941.1572114}}


\bibitem[Lee et~al\mbox{.}(2025)]%
        {lee2025setr}
\bibfield{author}{\bibinfo{person}{Dahyun Lee}, \bibinfo{person}{Yongrae Jo}, \bibinfo{person}{Haeju Park}, {and} \bibinfo{person}{Moontae Lee}.} \bibinfo{year}{2025}\natexlab{}.
\newblock \showarticletitle{Shifting from Ranking to Set Selection for Retrieval Augmented Generation}. In \bibinfo{booktitle}{\emph{Proceedings of ACL}}. \bibinfo{pages}{17606--17619}.
\newblock


\bibitem[Li et~al\mbox{.}(2026)]%
        {li2026memreranker}
\bibfield{author}{\bibinfo{person}{Chunyu Li}, \bibinfo{person}{Mengyuan Zhang}, \bibinfo{person}{Jingyi Kang}, \bibinfo{person}{Ding Chen}, \bibinfo{person}{Jiajun Shen}, \bibinfo{person}{Bo Tang}, \bibinfo{person}{Xuanhe Zhou}, \bibinfo{person}{Feiyu Xiong}, {and} \bibinfo{person}{Zhiyu Li}.} \bibinfo{year}{2026}\natexlab{}.
\newblock \bibinfo{title}{{MemReranker}: Reasoning-Aware Reranking for Agent Memory Retrieval}.
\newblock \bibinfo{howpublished}{arXiv:2605.06132}.
\newblock


\bibitem[Maharana et~al\mbox{.}(2024)]%
        {maharana2024locomo}
\bibfield{author}{\bibinfo{person}{Adyasha Maharana}, \bibinfo{person}{Dong-Ho Lee}, \bibinfo{person}{Sergey Tulyakov}, \bibinfo{person}{Mohit Bansal}, \bibinfo{person}{Francesco Barbieri}, {and} \bibinfo{person}{Yuwei Fang}.} \bibinfo{year}{2024}\natexlab{}.
\newblock \showarticletitle{Evaluating Very Long-Term Conversational Memory of {LLM} Agents}. In \bibinfo{booktitle}{\emph{Proceedings of ACL}}. \bibinfo{pages}{13851--13870}.
\newblock


\bibitem[Qing et~al\mbox{.}(2026)]%
        {qing2026utilmem}
\bibfield{author}{\bibinfo{person}{Peijun Qing}, \bibinfo{person}{Fobo Shi}, {and} \bibinfo{person}{Soroush Vosoughi}.} \bibinfo{year}{2026}\natexlab{}.
\newblock \showarticletitle{{UTILMEM}: Benchmarking Evidence Utilization in Long-Term Conversational Memory}. In \bibinfo{booktitle}{\emph{Proceedings of EMNLP}}. \bibinfo{pages}{37249--37272}.
\newblock
\href{https://doi.org/10.18653/2026.emnlp-main.1639}{doi:\nolinkurl{10.18653/2026.emnlp-main.1639}}


\bibitem[{Qwen Team}(2025)]%
        {qwen2025qwen3}
\bibfield{author}{\bibinfo{person}{{Qwen Team}}.} \bibinfo{year}{2025}\natexlab{}.
\newblock \bibinfo{title}{{Qwen3} Technical Report}.
\newblock \bibinfo{howpublished}{arXiv:2505.09388}.
\newblock


\bibitem[Robertson and Zaragoza(2009)]%
        {robertson2009bm25}
\bibfield{author}{\bibinfo{person}{Stephen Robertson} {and} \bibinfo{person}{Hugo Zaragoza}.} \bibinfo{year}{2009}\natexlab{}.
\newblock \showarticletitle{The Probabilistic Relevance Framework: {BM25} and Beyond}.
\newblock \bibinfo{journal}{\emph{Foundations and Trends in Information Retrieval}} \bibinfo{volume}{3}, \bibinfo{number}{4} (\bibinfo{year}{2009}), \bibinfo{pages}{333--389}.
\newblock
\href{https://doi.org/10.1561/1500000019}{doi:\nolinkurl{10.1561/1500000019}}


\bibitem[Shao et~al\mbox{.}(2025)]%
        {shao2025reasonir}
\bibfield{author}{\bibinfo{person}{Rulin Shao}, \bibinfo{person}{Rui Qiao}, \bibinfo{person}{Varsha Kishore}, \bibinfo{person}{Niklas Muennighoff}, \bibinfo{person}{Xi~Victoria Lin}, \bibinfo{person}{Daniela Rus}, \bibinfo{person}{Bryan Kian~Hsiang Low}, \bibinfo{person}{Sewon Min}, \bibinfo{person}{Wen-tau Yih}, \bibinfo{person}{Pang~Wei Koh}, {and} \bibinfo{person}{Luke Zettlemoyer}.} \bibinfo{year}{2025}\natexlab{}.
\newblock \showarticletitle{{ReasonIR}: Training Retrievers for Reasoning Tasks}. In \bibinfo{booktitle}{\emph{Proceedings of COLM}}.
\newblock


\bibitem[Sun et~al\mbox{.}(2023)]%
        {sun2023rankgpt}
\bibfield{author}{\bibinfo{person}{Weiwei Sun}, \bibinfo{person}{Lingyong Yan}, \bibinfo{person}{Xinyu Ma}, \bibinfo{person}{Shuaiqiang Wang}, \bibinfo{person}{Pengjie Ren}, \bibinfo{person}{Zhumin Chen}, \bibinfo{person}{Dawei Yin}, {and} \bibinfo{person}{Zhaochun Ren}.} \bibinfo{year}{2023}\natexlab{}.
\newblock \showarticletitle{Is {ChatGPT} Good at Search? Investigating Large Language Models as Re-Ranking Agents}. In \bibinfo{booktitle}{\emph{Proceedings of EMNLP}}. \bibinfo{pages}{14918--14937}.
\newblock


\bibitem[Tan et~al\mbox{.}(2025)]%
        {tan2025rmm}
\bibfield{author}{\bibinfo{person}{Zhen Tan}, \bibinfo{person}{Jun Yan}, \bibinfo{person}{I-Hung Hsu}, \bibinfo{person}{Rujun Han}, \bibinfo{person}{Zifeng Wang}, \bibinfo{person}{Long Le}, \bibinfo{person}{Yiwen Song}, \bibinfo{person}{Yanfei Chen}, \bibinfo{person}{Hamid Palangi}, \bibinfo{person}{George Lee}, \bibinfo{person}{Anand~Rajan Iyer}, \bibinfo{person}{Tianlong Chen}, \bibinfo{person}{Huan Liu}, \bibinfo{person}{Chen-Yu Lee}, {and} \bibinfo{person}{Tomas Pfister}.} \bibinfo{year}{2025}\natexlab{}.
\newblock \showarticletitle{In Prospect and Retrospect: Reflective Memory Management for Long-Term Personalized Dialogue Agents}. In \bibinfo{booktitle}{\emph{Proceedings of ACL}}. \bibinfo{pages}{8416--8439}.
\newblock


\bibitem[Tao et~al\mbox{.}(2026)]%
        {tao2026memconflict}
\bibfield{author}{\bibinfo{person}{Zhen Tao}, \bibinfo{person}{Jinxiang Zhao}, \bibinfo{person}{Peng Liu}, \bibinfo{person}{Dinghao Xi}, \bibinfo{person}{Yanfang Chen}, \bibinfo{person}{Wei Xu}, {and} \bibinfo{person}{Zhiyu Li}.} \bibinfo{year}{2026}\natexlab{}.
\newblock \bibinfo{title}{{MemConflict}: Evaluating Long-Term Memory Systems Under Memory Conflicts}.
\newblock \bibinfo{howpublished}{arXiv:2605.20926}.
\newblock


\bibitem[Weller et~al\mbox{.}(2024)]%
        {nev2024}
\bibfield{author}{\bibinfo{person}{Orion Weller}, \bibinfo{person}{Dawn Lawrie}, {and} \bibinfo{person}{Benjamin Van~Durme}.} \bibinfo{year}{2024}\natexlab{}.
\newblock \showarticletitle{{NevIR}: Negation in Neural Information Retrieval}. In \bibinfo{booktitle}{\emph{Proceedings of EACL}}. \bibinfo{pages}{2274--2287}.
\newblock
\href{https://doi.org/10.18653/v1/2024.eacl-long.139}{doi:\nolinkurl{10.18653/v1/2024.eacl-long.139}}


\bibitem[Wu et~al\mbox{.}(2025)]%
        {wu2025longmemeval}
\bibfield{author}{\bibinfo{person}{Di Wu}, \bibinfo{person}{Hongwei Wang}, \bibinfo{person}{Wenhao Yu}, \bibinfo{person}{Yuwei Zhang}, \bibinfo{person}{Kai-Wei Chang}, {and} \bibinfo{person}{Dong Yu}.} \bibinfo{year}{2025}\natexlab{}.
\newblock \showarticletitle{{LongMemEval}: Benchmarking Chat Assistants on Long-Term Interactive Memory}. In \bibinfo{booktitle}{\emph{Proceedings of ICLR}}.
\newblock


\bibitem[Zhang et~al\mbox{.}(2025b)]%
        {mrag2025}
\bibfield{author}{\bibinfo{person}{Siyue Zhang}, \bibinfo{person}{Yuxiang Xue}, \bibinfo{person}{Yiming Zhang}, \bibinfo{person}{Xiaobao Wu}, \bibinfo{person}{Anh~Tuan Luu}, {and} \bibinfo{person}{Chen Zhao}.} \bibinfo{year}{2025}\natexlab{b}.
\newblock \showarticletitle{{MRAG}: A Modular Retrieval Framework for Time-Sensitive Question Answering}. In \bibinfo{booktitle}{\emph{Findings of EMNLP}}. \bibinfo{pages}{3080--3118}.
\newblock
\href{https://doi.org/10.18653/v1/2025.findings-emnlp.167}{doi:\nolinkurl{10.18653/v1/2025.findings-emnlp.167}}


\bibitem[Zhang et~al\mbox{.}(2025a)]%
        {zhang2025qwenembedding}
\bibfield{author}{\bibinfo{person}{Yanzhao Zhang}, \bibinfo{person}{Mingxin Li}, \bibinfo{person}{Dingkun Long}, \bibinfo{person}{Xin Zhang}, \bibinfo{person}{Huan Lin}, \bibinfo{person}{Baosong Yang}, \bibinfo{person}{Pengjun Xie}, \bibinfo{person}{An Yang}, \bibinfo{person}{Dayiheng Liu}, \bibinfo{person}{Junyang Lin}, \bibinfo{person}{Fei Huang}, {and} \bibinfo{person}{Jingren Zhou}.} \bibinfo{year}{2025}\natexlab{a}.
\newblock \bibinfo{title}{{Qwen3 Embedding}: Advancing Text Embedding and Reranking through Foundation Models}.
\newblock \bibinfo{howpublished}{arXiv:2506.05176}.
\newblock


\end{thebibliography}
